%% file: main.tex
\pdfoutput=1
\documentclass[10pt,twocolumn,letterpaper]{article}
\usepackage[pagenumbers]{cvpr}
\input{preamble}
\input{tables/current_results}

\input{tables/pointcloud_results}
\definecolor{cvprblue}{rgb}{0.21,0.49,0.74}
\usepackage[pagebackref,breaklinks,colorlinks,allcolors=cvprblue]{hyperref}
\newcommand{\blfootnote}[1]{%
  \begingroup
  \begin{NoHyper}%
  \renewcommand{\thefootnote}{}%
  \footnotetext{#1}%
  \end{NoHyper}%
  \endgroup
}
\def\confName{CVPR}
\def\confYear{2027}
\title{VGGSaT: Learning Pose and Geometry in Orbit}
\author{
Yongzhao Sun$^{1*}$\qquad
Yinji Ge$^{1*}$\qquad
Guixu Zheng$^{2*}$\qquad
Xingyu Shao$^{1}$\\
Mengfan He$^{1}$\qquad
Xu Wu$^{1}$\qquad
Ziyang Meng$^{1\dagger}$\qquad
Fei Xing$^{1\dagger}$\\[0.35em]
$^{1}$Tsinghua University\qquad
$^{2}$Southern University of Science and Technology
}
\begin{document}
\makeatletter
\apptocmd{\@maketitle}{%
\begin{center}
    \includegraphics[width=0.98\textwidth]{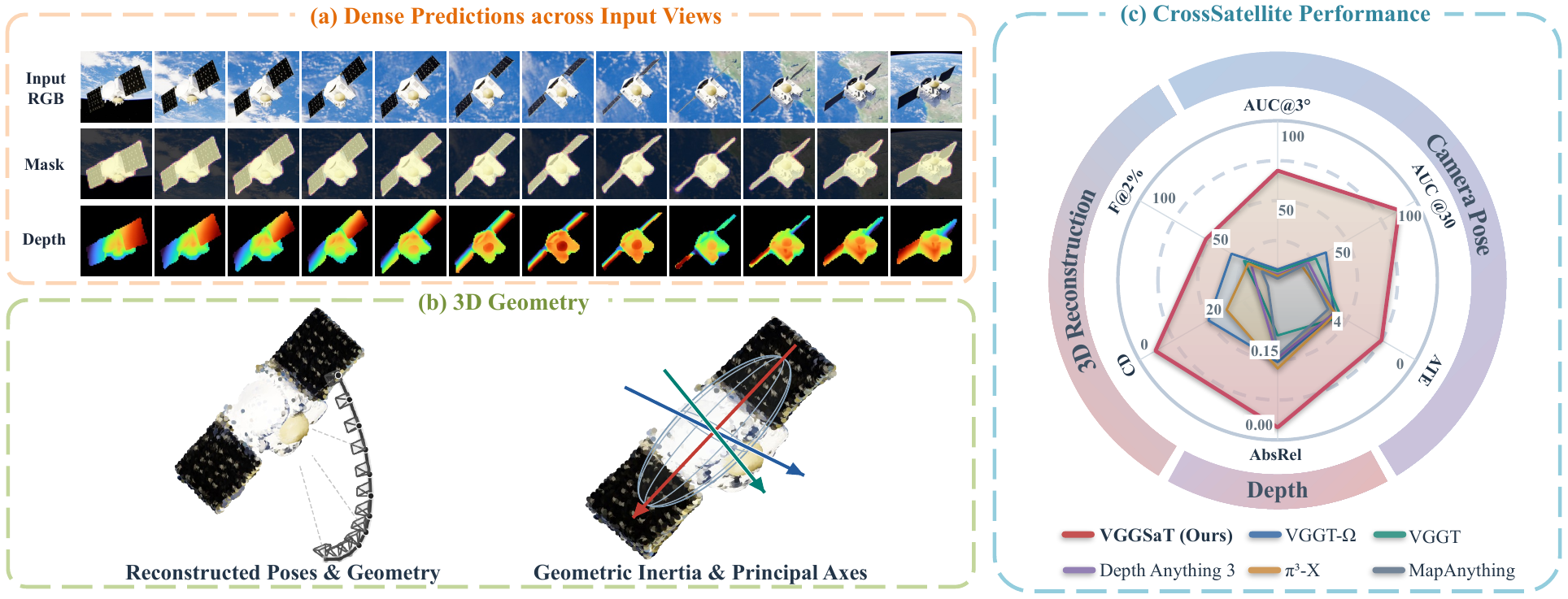}
    \captionof{figure}{\sat{} recovers spacecraft poses and 3D shape from RGB images.
    \emph{(a)} We show twelve views from CrossSatellite, together with the foreground masks and depth maps predicted by VGGSaT. The predicted foreground masks isolate the spacecraft from the background in the depth maps.
    \emph{(b)} VGGSaT reconstructs the spacecraft's 3D point cloud and camera trajectory (left). The same point cloud can also be used to obtain geometric inertia and principal-axis estimation (right).
    \emph{(c)} Quantitative results on CrossSatellite show that VGGSaT outperforms state-of-the-art methods in pose estimation and 3D reconstruction.}
    \label{fig:teaser}
\end{center}
}{}{}
\makeatother
\maketitle
\blfootnote{$^{*}$Equal contribution.\quad $^{\dagger}$Corresponding authors.}
\input{sec/0_abstract}
\input{sec/1_intro}
\input{sec/2_related_work}
\input{sec/4_method}
\input{sec/3_data}
\input{sec/5_experiments}

\input{sec/6_conclusion}

{
  \small
  \bibliographystyle{ieeenat_fullname}
  \bibliography{main}
}
\end{document}

%% file: preamble.tex
\usepackage{graphicx}
\usepackage{amsmath,amssymb}
\usepackage{pifont}
\newcommand{\editedann}{\ding{46}}
\usepackage{booktabs}
\usepackage{multirow}
\usepackage{array}
\usepackage{tabularx}
\usepackage{colortbl}
\usepackage{microtype}
\usepackage{tikz}
\usetikzlibrary{arrows.meta,positioning,calc,fit}
\definecolor{satnavy}{HTML}{24445C}
\definecolor{satteal}{HTML}{1C7B79}
\definecolor{satgold}{HTML}{A16A27}
\newcommand{\sat}{VGGSaT}
\newcommand{\vomega}{VGGT-$\Omega$}

%% file: tables/current_results.tex
\newcommand{\PoseResultsTable}{%
\begin{table}[t]
\caption{\textbf{Pose estimation on held-out test data.} AUC (\%) on 774 synthetic and 320 real test groups, each with 10 views. Higher AUC is better, with bold and underline marking the best two results. $K^*$ denotes calibrated intrinsics. Time is measured per 10-view input, including preprocessing and output decoding.}
\label{tab:pose}\label{tab:current12}\label{tab:real}
\centering\footnotesize\setlength{\tabcolsep}{2pt}\renewcommand{\arraystretch}{1.05}
\begin{tabularx}{\columnwidth}{l*{5}{>{\centering\arraybackslash}X}}
\toprule
& \multicolumn{2}{c}{Synthetic} & \multicolumn{2}{c}{Real} & Time \\
\cmidrule(lr){2-3}\cmidrule(l){4-5}
Method & $3^\circ$ & $30^\circ$ & $3^\circ$ & $30^\circ$ & (ms) \\
\midrule
SP+LG+M++ ($K^*$) & \underline{13.44} & 34.80 & \underline{1.25} & 16.13 & 384 \\
VGGT~\cite{vggt} & 5.89 & 28.09 & 1.13 & 18.80 & 642 \\
$\pi^3$-X~\cite{pi3} & 2.61 & 17.76 & 1.05 & 15.83 & 605 \\
DA3~\cite{da3} & 3.64 & 22.37 & 0.93 & 20.58 & 684 \\
MapAnything~\cite{mapanything} & 1.10 & 20.66 & 0.05 & 8.68 & 569 \\
\vomega{}~\cite{omega} & 7.04 & \underline{35.31} & 1.04 & \underline{22.62} & 390 \\
\midrule
\rowcolor{satnavy!8}
\sat{} & \textbf{70.77} & \textbf{89.48} & \textbf{8.90} & \textbf{45.56} & 394 \\
\bottomrule
\end{tabularx}

\end{table}
}

%% file: tables/pointcloud_results.tex
\newcommand{\GeometryDepthResultsTable}{%
\begin{table}[t]
\caption{\textbf{Depth estimation and 3D reconstruction.} Results on 772 synthetic and 192 real 10-view groups. AbsRel averages groups; CD averages dataset sources. Lower is better.}
\label{tab:pointcloud}\label{tab:geomdepth}
\centering\footnotesize\setlength{\tabcolsep}{2pt}\renewcommand{\arraystretch}{1.05}
\begin{tabularx}{\columnwidth}{l*{5}{>{\centering\arraybackslash}X}}
\toprule
& \multicolumn{2}{c}{Synthetic} & \multicolumn{2}{c}{Real} & Time \\
\cmidrule(lr){2-3}\cmidrule(l){4-5}
Method & AbsRel & CD & AbsRel & CD & (ms) \\
\midrule
VGGT~\cite{vggt} & 0.2013 & 38.32 & 0.0342 & 9.02 & 642 \\
$\pi^3$-X~\cite{pi3} & \underline{0.1374} & 27.47 & 0.0397 & 9.90 & 605 \\
DA3~\cite{da3} & 0.1580 & 38.10 & 0.0422 & 7.91 & 684 \\
MapAnything~\cite{mapanything} & 0.1623 & 39.12 & 0.0681 & 23.92 & 569 \\
\vomega{}~\cite{omega} & 0.1500 & 21.62 & \underline{0.0294} & 8.33 & 390 \\
\midrule
\rowcolor{satnavy!8}
\sat{} & \textbf{0.0236} & \underline{5.91} & \textbf{0.0256} & \underline{3.76} & 394 \\
\rowcolor{satnavy!8}
\sat{} (GT mask) & \textbf{0.0236} & \textbf{4.76} & \textbf{0.0256} & \textbf{3.57} & 394 \\
\bottomrule
\end{tabularx}

\end{table}
}

\newcommand{\AblationResultsTable}{%
\begin{table}[t]
\caption{\textbf{Architecture and loss ablations.} Combined synthetic and real 10-view tests. AbsRel averages groups; CD uses GT masks for all variants and averages eight dataset sources. \vomega{} finetune uses the base model and geometry losses; each w/o removes one module or loss from full \sat{}.}
\label{tab:ablation_structure}
\centering\small\setlength{\tabcolsep}{3pt}\renewcommand{\arraystretch}{1.04}
\begin{tabularx}{\columnwidth}{>{\raggedright\arraybackslash}Xrrr}
\toprule
Condition & AUC@30 & AbsRel & CD \\ \midrule
\vomega{} finetune & 76.17 & 0.02463 & 5.36 \\
w/o Asym. FG Conditioning & 76.54 & 0.02446 & 5.28 \\
w/o Mask head & 76.81 & 0.02408 & \underline{5.11} \\
w/o $\mathcal L_{\rm relief}$ & 76.85 & 0.02398 & 5.15 \\
w/o $\mathcal L_{\rm trel}$ & \underline{77.07} & \textbf{0.02395} & 5.20 \\
\midrule
\rowcolor{satnavy!8}
\sat{} (GT mask) & \textbf{77.37} & \underline{0.02397} & \textbf{4.61} \\
\bottomrule\end{tabularx}

\end{table}
}

\newcommand{\RealSpaceflightResultsTable}{%
\begin{table}[t]
\caption{\textbf{Zero-shot real spaceflight evaluation.} Reference poses and depth come from released mission geometry. Each metric averages its included missions equally. CD uses orbital sequences with mission-calibrated intrinsics and original predicted depth.}
\label{tab:real_spaceflight}
\centering\footnotesize\setlength{\tabcolsep}{2.2pt}\renewcommand{\arraystretch}{1.04}
\begin{tabularx}{\columnwidth}{l*{4}{>{\centering\arraybackslash}X}}
\toprule
Method & AUC@$3^\circ$ & AUC@$30^\circ$ & AbsRel & CD \\
\midrule
VGGT~\cite{vggt} & 2.23 & 42.86 & 0.0791 & 50.99 \\
$\pi^3$-X~\cite{pi3} & \underline{2.74} & 60.61 & \underline{0.0462} & 103.79 \\
DA3~\cite{da3} & 1.02 & 35.12 & 0.0733 & 99.17 \\
MapAnything~\cite{mapanything} & 0.05 & 22.98 & 0.0656 & 85.19 \\
\vomega{}~\cite{omega} & 2.69 & \underline{61.10} & 0.0744 & 57.37 \\
\midrule
\rowcolor{satnavy!8}
\sat{} & \textbf{11.34} & \textbf{78.54} & \textbf{0.0233} & \underline{35.18} \\
\rowcolor{satnavy!8}
\sat{} (GT mask) & \textbf{11.34} & \textbf{78.54} & \textbf{0.0233} & \textbf{34.80} \\
\bottomrule
\end{tabularx}
\end{table}
}

\newcommand{\InertiaResultsTable}{%
\begin{table}[t]
\caption{\textbf{Geometric inertia and principal-axis estimation.} Errors on 651 unseen 10-view groups: 643 synthetic and 8 real groups. Lower is better.}
\label{tab:inertia}
\centering\small\setlength{\tabcolsep}{3pt}\renewcommand{\arraystretch}{1.04}
\begin{tabularx}{\columnwidth}{l*{3}{>{\centering\arraybackslash}X}}
\toprule
Method & $\|\Delta\hat I\|_F$ & $\|\Delta\boldsymbol\lambda\|_2$ & $\theta_1$ ($^\circ$) \\
\midrule
VGGT~\cite{vggt} & 0.3665 & 0.1224 & 53.18 \\
$\pi^3$-X~\cite{pi3} & 0.3243 & 0.1128 & 49.48 \\
DA3~\cite{da3} & 0.3253 & 0.1108 & 50.29 \\
MapAnything~\cite{mapanything} & 0.2012 & 0.0758 & 32.09 \\
\vomega{}~\cite{omega} & 0.2912 & 0.0986 & 42.62 \\
\midrule
\rowcolor{satnavy!8}
\sat{} & \underline{0.0746} & \underline{0.0446} & \underline{11.22} \\
\rowcolor{satnavy!8}
\sat{} (GT mask) & \textbf{0.0513} & \textbf{0.0220} & \textbf{8.36} \\
\bottomrule
\end{tabularx}
\end{table}
}

%% file: sec/0_abstract.tex
\begin{abstract}
We introduce \sat{}, a feed-forward model for multi-view spacecraft pose and 3D shape reconstruction in orbit.
Sparse foreground occupancy, specular reflections, and extreme illumination make orbital imagery challenging for conventional correspondence approaches and general 3D foundation models.
Our key insight is that foreground-aware scene tokens can guide both pose estimation and geometric reconstruction in large-scale 3D foundation models.
To this end, \sat{} conditions scene tokens before multi-view aggregation and camera tokens afterward under patch-level foreground supervision.
Alongside geometry, it predicts dense foreground probabilities to isolate the spacecraft surface.
To preserve fine surface detail and improve relative pose estimation, we complement this design with depth relief and relative translation losses.
To train and evaluate our approach, we assemble CrossSatellite from 10 existing datasets and our own synthetic spacecraft renderings.
The collection comprises 544,355 synthetic and real images of 172 targets, with unified geometric annotations and standardized training and evaluation protocols.
Experiments on CrossSatellite demonstrate that \sat{} achieves state-of-the-art performance in pose estimation and 3D reconstruction, with strong generalization to unseen targets and real imagery.
The reconstructed surfaces also support geometric inertia and principal-axis estimation on CrossSatellite.
Beyond CrossSatellite, we demonstrate zero-shot generalization to real in-orbit imagery.
\end{abstract}

%% file: sec/1_intro.tex
\section{Introduction}
\label{sec:intro}
On-orbit servicing, inspection, and debris removal require a servicer spacecraft to safely approach and observe non-cooperative targets that may be defunct~\cite{shirt,spe3r_plus}.
Lightweight, passive onboard cameras offer a practical means of tracking the target's relative position and orientation across views.
However, current approaches for spacecraft pose estimation mainly rely on a known 3D CAD model~\cite{swisscube,park2024robust}, which is often unavailable for unfamiliar or damaged targets.
Moreover, safe proximity operations require recovering the target's 3D shape, including protruding solar arrays and antennas, to guide approach planning and physical interaction.
These requirements motivate jointly estimating the relative pose and visible surface geometry of a spacecraft directly from multi-view images without a prior target model.

Conventional structure from motion (SfM) estimates camera poses and scene structure through feature matching, triangulation, and bundle adjustment~\cite{colmap}.
Learned detectors and matchers~\cite{superpoint,lightglue} and robust estimators~\cite{magsac} have updated such a pipeline.
More recently, 3D foundation models instead learn geometric priors that support reconstruction directly from multiple views~\cite{dust3r,mast3r,vggt,omega}.
Recent work has explored their use for sequential spacecraft pose estimation~\cite{chen2026sequential} and in-orbit 3D reconstruction~\cite{inorbitmap}.
However, adapting 3D foundation models to orbital imagery poses distinct challenges for both multi-view feature aggregation and geometric supervision.
First, the spacecraft often occupies only a small fraction of the frame, while repetitive solar arrays, specular reflections, and harsh shadows obscure reliable visual cues during cross-view aggregation~\cite{swisscube,speedplus}.
Second, at long range, fine depth relief is easily dwarfed by the overall target distance, and varying camera-to-target scales make relative pose estimation sensitive to small position errors.

We introduce \sat{}, built on the 3D foundation model \vomega{}~\cite{omega}, to jointly predict cameras and spacecraft 3D shape from RGB images (see \cref{fig:teaser}).
Our key insight is to guide shared scene tokens and camera estimation with foreground supervision.
Before aggregation, image features condition the scene tokens, while afterward, foreground probabilities emphasize target features for camera prediction.
Both stages learn patch-level foreground predictions, while a dense mask head shares depth features to isolate the reconstructed spacecraft surface from the background.
To preserve local 3D shape and improve relative pose estimation, we also add depth relief and relative translation losses.

We assemble CrossSatellite for training and evaluation by combining 10 existing datasets with 124,064 newly rendered images.
The collection contains 544,355 synthetic and real images of 172 spacecraft targets.
We unify camera coordinate conventions and geometric labels, and add depth annotations where 3D models and poses are available.
We match targets across datasets to keep held-out spacecraft out of training.
The protocol defines training, validation, and test splits, with separate evaluations of generalization to unseen targets and transfer to real imagery (\cref{sec:data}).

On CrossSatellite, \sat{} achieves state-of-the-art pose estimation and 3D reconstruction, with substantial improvements over pretrained 3D foundation models.
Its gains on unseen spacecraft and real imagery demonstrate generalization across targets and imaging conditions.
Together, \sat{} and CrossSatellite enable feed-forward spacecraft reconstruction at scale, opening new opportunities for passive 3D perception of non-cooperative space targets in orbit.

%% file: sec/2_related_work.tex
\section{Related Work}
\label{sec:related}

\noindent\textbf{Spacecraft pose estimation and 3D reconstruction.}
For targets with known CAD geometry, methods using a single image discretize pose space for classification~\cite{sharma2018pose}, recover pose from 2D keypoints with multi-task or 3D structural supervision~\cite{swisscube,park2024robust,perez2023spacecraft}, or regress pose directly for efficient inference~\cite{fastpose_vit}.
Sequence-based methods further exploit multi-view observations via token merging~\cite{chen2026sequential} or learned odometry with orbital filtering~\cite{spe3r_plus}.
When a target model is unavailable, recovering 3D shape becomes a necessary part of the perception task: SAT-SQ~\cite{spe3r} predicts a superquadric assembly from one image, while DreamSat~\cite{mathihalli2024dreamsatgeneral3dmodel} leverages generative priors for novel views and 3D shape recovery.

\input{figures/overview}

\begingroup\setlength{\parskip}{0pt}
General 3D foundation models learn dense geometric priors across scenes, evolving from pairwise reconstruction in DUSt3R~\cite{dust3r} and MASt3R~\cite{mast3r} to multi-view architectures such as Fast3R~\cite{fast3r}, VGGT~\cite{vggt}, $\pi^3$~\cite{pi3}, and \vomega{}~\cite{omega}, with In-Orbit MapAnything~\cite{inorbitmap} adapting such priors to spacecraft via DoRA~\cite{dora}.
While specialized spacecraft estimators remain tied to CAD priors or coarse primitives and generic 3D foundation models lack target awareness in orbital scenes, \sat{} bridges this gap by adapting multi-view 3D foundation priors with foreground-guided aggregation and geometry supervision to jointly recover accurate poses and dense 3D shape from RGB views.
\par\endgroup

\noindent\textbf{Spacecraft datasets.}
Annotated in-orbit images remain scarce.
SPEED+~\cite{speedplus} pairs OpenGL renderings of Tango with physical mock-up photographs under simulated Earth albedo and direct solar illumination for synthetic-to-real pose evaluation, and SHIRT~\cite{shirt} extends this work to rendezvous trajectories.
FRESH~\cite{jawaid2026event} captures aligned RGB and event streams of three spacecraft models under harsh lighting alongside Blender renderings.
For CubeSats, SwissCube~\cite{swisscube} provides physically based renderings across wide ranges, while SPEED-UE-Cube~\cite{uecube} renders a 3U CubeSat across random poses and a rendezvous trajectory.
To expand 3D shape diversity and dense annotations, SPE3R~\cite{spe3r} renders 64 spacecraft models with masks and poses, and SPE3R+~\cite{spe3r_plus} scales to 103 models with higher-resolution grayscale images and metric depth.
SpaceSense-Bench~\cite{spacesense}, RDCS~\cite{rdcs}, and SPARD~\cite{spard} further provide synthetic RGB-D sequences with dense geometry or part annotations for pose estimation and 3D reconstruction.
Because each benchmark targets a narrow regime with incompatible conventions, we construct CrossSatellite to unify all ten synthetic and real sources alongside new renderings for scalable training and evaluation.

%% file: figures/overview.tex
\begin{figure*}[t]
\centering
\includegraphics[width=\textwidth]{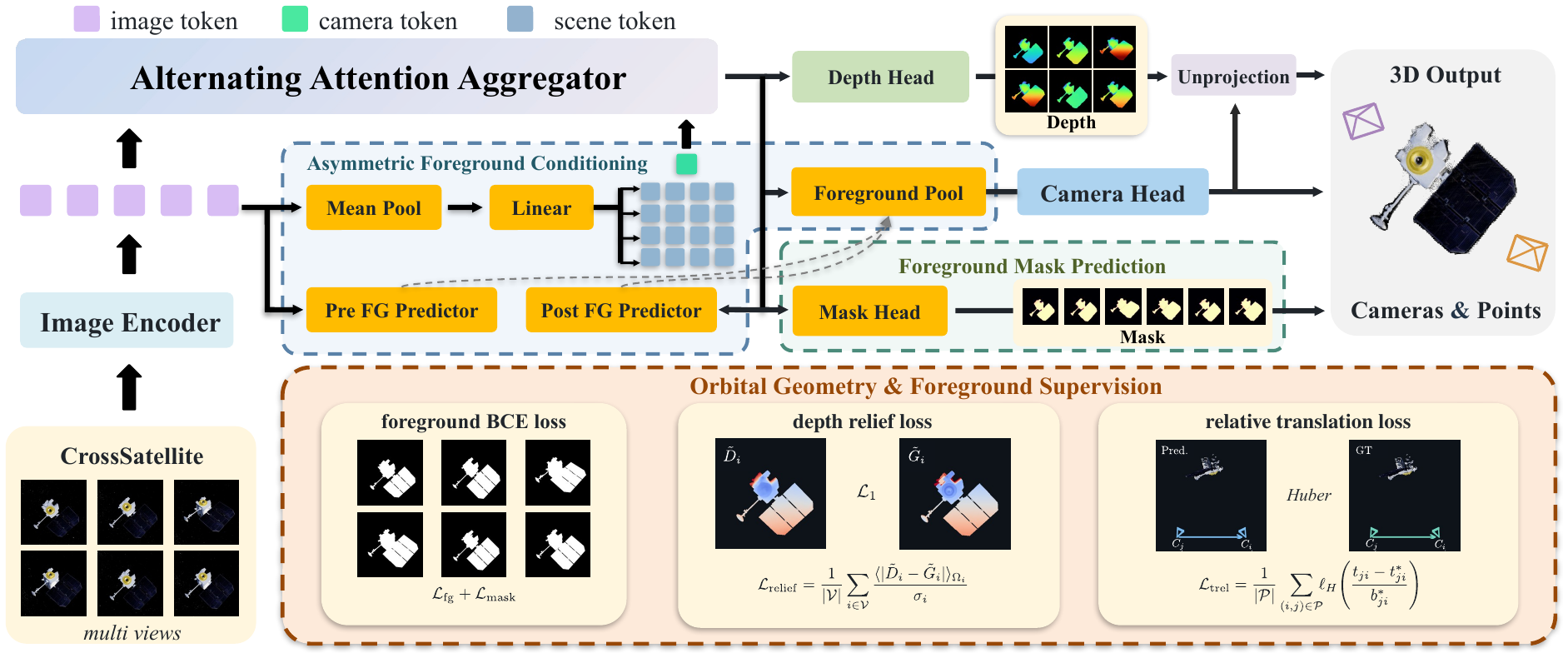}
\caption{\textbf{Overview of \sat{}.}
From RGB views, \sat{} predicts camera poses and intrinsics, depth, and foreground probabilities.
Mean-pooled features condition scene tokens before aggregation, while foreground-weighted features guide pose estimation afterward.
A mask head separates the spacecraft from the background.
Foreground supervision and geometric losses train the model, with depth relief and relative translation losses preserving surface detail and relative pose.}
\label{fig:overview}
\end{figure*}

%% file: sec/4_method.tex
\section{Method}
\label{sec:method}

\sat{} adapts \vomega{}~\cite{omega} for spacecraft pose estimation and 3D reconstruction (\cref{fig:overview}).
Asymmetric foreground conditioning initializes scene tokens with an image-wide summary before aggregation and guides camera estimation with foreground-weighted pooling afterward.
A jointly trained mask head isolates reconstructed spacecraft surfaces from the background, while depth relief and relative translation losses supervise 3D shape and relative pose.

\subsection{Preliminaries}
Given $N$ RGB views of a space scene, we jointly estimate the camera parameters and reconstruct the target's 3D shape.
Our implementation follows \vomega{}~\cite{omega}, whose vision transformer encoder extracts patch features (image tokens) per view.
Each view's tokens are paired with a camera token and $R$ scene tokens~\cite{darcet2024registers,omega} that collect scene information.
The aggregator then alternates frame attention within images and global or register attention across views to share geometric context.

From the aggregated features, the camera head reads the camera and scene tokens to predict each view's rotation $R_i$, translation $t_i$, and intrinsics $K_i$.
A shared dense head combines image tokens from four aggregation stages to predict depth $D_i$ and confidence $C_i$ at the input resolution.
Our foreground (FG) modules additionally predict patch probabilities $p_i$ for camera estimation and dense FG probabilities $q_i$ for surface extraction.
Together, the cameras and depths place each pixel in a common 3D coordinate system:
\begin{equation}
 X_i(u)=R_i^\top\!\left(D_i(u)K_i^{-1}u-t_i\right),
 \label{eq:unproject}
\end{equation}
where $u=(x,y,1)^\top$ is a homogeneous pixel coordinate, $[R_i\mid t_i]$ maps world points to camera coordinates, and the first camera defines the reference frame.

\subsection{Asymmetric Foreground Conditioning}
\label{sec:conditioning}
In \vomega{}~\cite{omega}, camera and scene tokens start from learned embeddings, and their aggregated representations are used to predict camera parameters.
For orbital images, the spacecraft may occupy only a small part of the frame, making it necessary to identify target-related features while preserving the context needed for multi-view reasoning.
We introduce asymmetric foreground conditioning (\cref{fig:overview}): each image conditions its scene tokens before aggregation, and foreground probabilities guide camera estimation afterward.

Before aggregation, we use the mean encoder feature of each image to condition its initial scene tokens.
This gives the learned tokens information about the current view before they exchange information across views.
We use uniform pooling because foreground predictions at this stage have not yet benefited from multi-view context.
Using them to initialize the scene tokens could propagate their errors into subsequent aggregation.
In parallel, a pre FG predictor estimates patch logits $z_i^{\rm pre}$ from the encoder features.
These predictions receive patch-level supervision and are later combined with the post predictions for camera estimation.

\begin{figure}[t]
\centering
\includegraphics[width=\columnwidth]{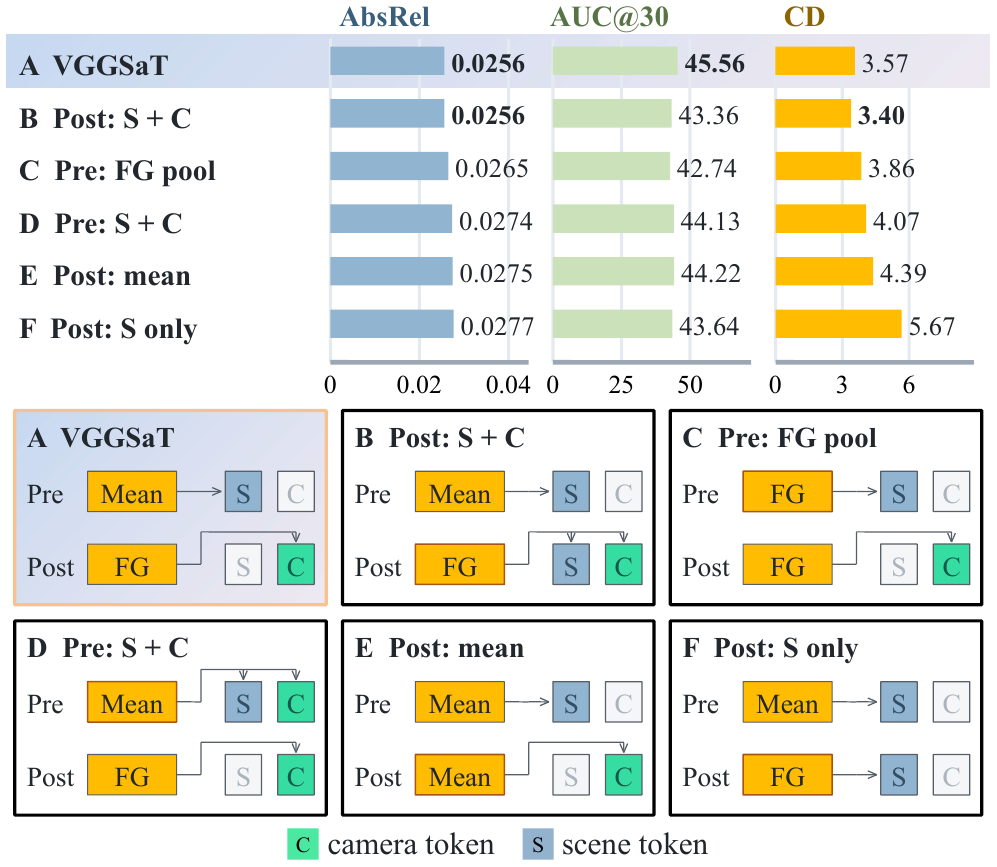}
\caption{\textbf{Conditioning design choices.}
Real-image performance (top) and the corresponding pooling and token-update paths (bottom).
B--F each change one design choice relative to VGGSaT (A).}
\label{fig:mechanism_vis}
\end{figure}

After aggregation, a post FG predictor estimates logits $z_i^{\rm post}$ from image features that have exchanged information across views.
We combine the single-view and multi-view predictions in logit space to obtain patch FG probabilities:
\begin{equation}
 p_i=\sigma\!\left(\tfrac12(z_i^{\rm pre}+z_i^{\rm post})\right).
 \label{eq:fgpool}
\end{equation}
The foreground pool normalizes these probabilities across patches and uses them to average the final image features, assigning larger weights to patches predicted to contain foreground.
The pooled features update only the final camera token, which is then read together with the scene tokens by the camera head.
\Cref{fig:mechanism_vis} compares this design with alternative pooling and token updates.

We train the two FG predictors separately using the same ground-truth (GT) masks.
Each mask $M_i$ is max-pooled to patch labels $\hat p_i$, with a positive label whenever a patch contains a spacecraft pixel.
This keeps thin structures such as antennas represented in the foreground targets.
We use class-balanced binary cross-entropy (BCE), averaging foreground and background contributions separately and weighting them equally.
Over mask-labeled views $\mathcal V$, the two losses are
\begin{equation}
 \begin{aligned}
 \mathcal L_{\rm fg}^{\rm pre}
 &=\frac{1}{|\mathcal V|}\sum_{i\in\mathcal V}
 \operatorname{BCE}_{\rm bal}\!\left(\sigma(z_i^{\rm pre}),\hat p_i\right),\\
 \mathcal L_{\rm fg}^{\rm post}
 &=\frac{1}{|\mathcal V|}\sum_{i\in\mathcal V}
 \operatorname{BCE}_{\rm bal}\!\left(\sigma(z_i^{\rm post}),\hat p_i\right).
 \end{aligned}
 \label{eq:lfg}
\end{equation}
Here $\mathcal L_{\rm fg}^{\rm pre}$ supervises foreground discrimination from single-view appearance, while $\mathcal L_{\rm fg}^{\rm post}$ supervises foreground prediction after multi-view aggregation.
The two losses are added with equal weights, i.e., $\mathcal L_{\rm fg}=\mathcal L_{\rm fg}^{\rm pre}+\mathcal L_{\rm fg}^{\rm post}$, forming the patch-level foreground supervision in \cref{fig:overview}.

\subsection{Foreground Mask Prediction}
\label{sec:foreground}
Foreground conditioning identifies image regions useful for pose estimation, while surface reconstruction requires an accurate mask to separate the spacecraft from the background.
The patch probabilities $p_i$ are trained to indicate foreground presence: a patch intersecting an antenna may receive a high score even when most of its pixels are background.
Upsampling these scores carries this ambiguity into the selection of 3D points.
We therefore learn an input-resolution probability map $q_i$ that predicts which pixels belong to the spacecraft.

Depth and foreground masks provide complementary information for reconstruction.
Depth estimates where a surface lies along a viewing ray, while the foreground mask identifies which pixels belong to the spacecraft~\cite{shi2018satseg}.
We predict $q_i$ from the depth head's fused multi-stage features, which encode spatial information and incorporate context from other views.

We train the mask head with $\mathcal L_{\rm mask}$, using the same class-balanced BCE as in \cref{eq:lfg} with input-resolution masks $M_i$.
Unlike patch-level labels, pixel masks distinguish spacecraft pixels from background pixels and provide supervision for thin appendages at the input image resolution.
At inference, the model jointly predicts cameras, depths, and $q_i$ from RGB images.
Thresholding $q_i(u)$ at $0.5$ selects the depth pixels to unproject with the predicted cameras (\cref{eq:unproject}).
Combining these points across views yields the reconstructed spacecraft surface.

\input{tables/data_inventory}
\input{tables/data_scaling}

\subsection{Training Objectives}
\label{sec:loss}
We extend the base geometric objective $\mathcal L_{\rm base}$ with foreground, depth relief, and relative translation losses.
Each sequence normalizes translation, depth, and point targets by the mean distance of valid ground-truth points from the first camera.

At long range, local depth variations are small relative to the target's mean depth.
Our depth relief loss compares centered depths over valid foreground pixels $\Omega_i$:
\begin{equation}
 \mathcal L_{\rm relief}=\frac{1}{|\mathcal V|}\sum_{i\in\mathcal V}
 \frac{\langle|(D_i-\bar D_i)-(G_i-\bar G_i)|\rangle_{\Omega_i}}
 {\sigma_i},
 \label{eq:relief}
\end{equation}
Here, $\bar D_i$ and $\bar G_i$ are the predicted and reference mean depths over $\Omega_i$, and $\sigma_i$ is the reference depth standard deviation over the same pixels.
$\mathcal V$ denotes the supervised views, and $\langle\cdot\rangle_{\Omega_i}$ averages over $\Omega_i$.
Centering isolates surface variation at scale $\sigma_i$, while the base depth loss supervises overall range.

To handle varying translation magnitudes across view pairs $i<j$, we scale each pair's error by its reference camera baseline length.
With $R_{ji}=R_jR_i^\top$, $t_{ji}=t_j-R_{ji}t_i$, and reference quantities starred, the relative translation loss is
\begin{equation}
 \mathcal L_{\rm trel}=\frac{1}{|\mathcal P|}\sum_{(i,j)\in\mathcal P}
 \ell_{\mathrm{H}}\!\left(\frac{t_{ji}-t^*_{ji}}{b^*_{ji}}\right),
 \label{eq:trel}
\end{equation}
where $b^*_{ji}$ is the reference baseline length in normalized training coordinates, $\mathcal P$ contains all view pairs, and $\ell_{\mathrm{H}}(\cdot)$ averages Smooth L1 over the three coordinates with unit threshold.

The complete objective is
\begin{equation}
 \mathcal L=\mathcal L_{\rm base}+\mathcal L_{\rm fg}+\mathcal L_{\rm mask}
 +1.5\mathcal L_{\rm relief}+0.25\mathcal L_{\rm trel},
 \label{eq:total}
\end{equation}
where $\mathcal L_{\rm base}=5(\mathcal L_{\rm cam}+\mathcal L_{\rm depth}+\mathcal L_{\rm point})$ combines the camera, confidence-weighted depth, and 3D point losses adopted from \vomega{}~\cite{omega}.

%% file: tables/data_inventory.tex
\begin{table*}[t]
\centering
\begin{minipage}{\textwidth}
\caption{\textbf{CrossSatellite dataset overview.} Image counts by split and annotation availability. Seen/unseen denotes targets present/absent in training. Targets shared across datasets are counted once in the total.}
\label{tab:data}
  \centering
  \small
  \newcommand{\nativeann}{\textcolor{satteal}{$\checkmark$}}
  \renewcommand{\editedann}{\textcolor{satgold}{\ding{46}}}
  \setlength{\tabcolsep}{7pt}
  \renewcommand{\arraystretch}{1.00}
  \begin{tabularx}{\linewidth}{Xrrrrrrcccl}
    \toprule
    \textbf{Source} & \textbf{Targets} & \textbf{Train} & \multicolumn{2}{c}{\textbf{Validation}} & \multicolumn{2}{c}{\textbf{Test}} & \multicolumn{4}{c}{\textbf{Annotations}} \\
    \cmidrule(lr){4-5}\cmidrule(lr){6-7}\cmidrule(l){8-11}
    & & & Unseen & Seen & Unseen & Seen & Pose & Depth & Mask & 3D model \\
    \midrule
    SpaceSense~\cite{spacesense} & 135 & 70,803 & 6,012 & -- & 13,357 & 668 & \editedann & \nativeann & \nativeann & -- \\
    RDCS~\cite{rdcs} & 8 & 5,326 & 960 & -- & 875 & -- & \nativeann & \editedann & \editedann & PLY \\
    SPARD~\cite{spard} & 3 & 150 & 150 & -- & -- & 150 & \nativeann & \nativeann & \editedann & UE \\
    SPE3R~\cite{spe3r} & 63 & 46,400 & 4,000 & 1,600 & 12,000 & -- & \nativeann & \editedann & \nativeann & OBJ \\
    SPE3R+~\cite{spe3r_plus} & 102 & 116,091 & 7,638 & 2,366 & 25,288 & -- & \nativeann & \nativeann & \nativeann & GLB / OBJ \\
    SwissCube~\cite{swisscube} & 1 & 12,170 & -- & 919 & -- & 8,522 & \nativeann & \editedann & \nativeann & PLY \\
    SPEED-UE-Cube~\cite{uecube} & 1 & 29,264 & -- & 736 & -- & 1,186 & \nativeann & \editedann & \editedann & STL \\
    \addlinespace[2pt]
    SPEED+~\cite{speedplus} & 1 & -- & -- & -- & 9,531$^{*}$ & -- & \nativeann & -- & -- & -- \\
    SHIRT~\cite{shirt} & 1 & -- & -- & -- & 9,484$^{*}$ & -- & \nativeann & -- & -- & -- \\
    FRESH~\cite{jawaid2026event} & 3 & 27,010 & -- & 274 & 2,415$^{*}$ & 4,946$^{*}$ & \nativeann & \editedann & -- & PC / STL \\
    \rowcolor{satnavy!6}
    Mix & 48 & 124,064 & -- & -- & -- & -- & \editedann & \editedann & \editedann & OBJ \\
    \midrule
    \rowcolor{satnavy!16}
    \textbf{Total} & \textbf{172} & \textbf{431,278} & \textbf{18,760} & \textbf{5,895} & \textbf{72,950} & \textbf{15,472} & & & & \\
    \bottomrule
  \end{tabularx}
  \par\vspace{3pt}
  {\scriptsize\raggedright
  \nativeann\ Released annotation, \editedann\ generated or corrected by us. \textit{Mix} contains our additional renders. $^{*}$Includes real-camera captures.\par}
\end{minipage}
\end{table*}

%% file: tables/data_scaling.tex
\begin{table}[t]
\caption{\textbf{Effect of training data scale on real test images.} We report area under the pose accuracy curve at $30^\circ$ (AUC@30, \%), absolute relative depth error (AbsRel), and Chamfer distance (CD, $\times100$). Higher AUC and lower errors are better (see \cref{sec:metrics}). The zero-data row uses pretrained \vomega{}.}
\label{tab:data_scaling}
\centering\small\setlength{\tabcolsep}{4pt}\renewcommand{\arraystretch}{1.05}
\begin{tabular*}{\columnwidth}{@{\extracolsep{\fill}}rrrrr@{}}
\toprule
Images (k) & Targets & AUC@30 & AbsRel & CD \\
\midrule
0.0 & 0 & 22.62 & 0.0294 & 8.33 \\
\addlinespace[2pt]
54.7 & 22 & \underline{43.20} & 0.0277 & 4.80 \\
110.0 & 40 & 42.75 & 0.0276 & 4.80 \\
217.0 & 73 & 42.81 & \underline{0.0266} & \underline{3.79} \\
431.3 & 136 & \textbf{45.56} & \textbf{0.0256} & \textbf{3.57} \\
\bottomrule\end{tabular*}

\end{table}

%% file: sec/3_data.tex
\section{Dataset}
\label{sec:data}

Prior spacecraft studies typically train and evaluate on a few datasets, with limited exploration of data scaling across sources under a unified protocol.
We construct CrossSatellite by combining ten existing datasets with our \texttt{Mix} renderings, yielding 544,355 images of 172 spacecraft targets (\cref{tab:data}).

\noindent\textbf{Data composition.}
Of 522,721 synthetic images, 124,064 are new \texttt{Mix} renders generated using BlenderProc2~\cite{blenderproc} from 48 spacecraft models in 3,877 sequences.
Among these are 437 pairs of sequences with identical camera trajectories and target geometry under different solar illumination, providing appearance variation with fixed cross-view geometry.
All 21,634 real images from \texttt{SPEED+}~\cite{speedplus}, \texttt{SHIRT}~\cite{shirt}, and \texttt{FRESH}~\cite{jawaid2026event} are held out for testing.
Their released poses support pose evaluation, while FRESH also provides reference geometry for depth and 3D reconstruction evaluation.

\noindent\textbf{Geometric annotations.}
We convert poses to a consistent world-to-camera representation and align RGB images, depth, and masks on the same image grid.
For sources with aligned CAD models, we render missing depth and masks using the annotated cameras.
We check silhouette agreement and exclude inconsistent regions from geometric labels.
See the supplementary material for processing details and examples.

\noindent\textbf{Training splits.}
We match target names and CAD assets across sources before assigning 136 targets to training, 10 to unseen validation, and 26 to unseen testing.
Seen validation and test views use training targets.
Tango in \texttt{SPEED+} and \texttt{SHIRT} and Satty in \texttt{FRESH} are held out together with all synthetic renders of their target models, testing generalization to unseen spacecraft in real images.
Cassini and SOHO test transfer to real images of seen targets.
Training groups contain 2--12 views, with crops of varying aspect ratios and approximately $416^2$ pixels per image.
RGB, depth, masks, and intrinsics receive consistent spatial transforms.
The main evaluation uses fixed ten-view groups.
At inference, inputs to \sat{} are resized to 512 pixels along the longer side.

\noindent\textbf{Data scale.}
We train \sat{} on four nested subsets for the same number of updates and evaluate on the same held-out real test set (\cref{tab:data_scaling}).
Expanding the training set from 54,677 images of 22 targets to 431,278 images of 136 targets raises AUC@30 on real images from $43.20\%$ to $45.56\%$, lowers depth AbsRel from $0.0277$ to $0.0256$, and reduces CD by $25.6\%$, from $4.80$ to $3.57$.
These results show that scaling training data can improve spacecraft pose estimation and 3D reconstruction.

%% file: sec/5_experiments.tex
\section{Experiments}
\label{sec:experiments}
\label{sec:metrics}

\input{tables/supported_target_results}
\PoseResultsTable

\noindent\textbf{Setup and metrics.}
We evaluate 10-view test groups across camera pose, dense depth, and 3D reconstruction, reporting median prediction latency on an RTX PRO 6000 Blackwell GPU.
Pose accuracy is measured by the area under the accuracy curve (AUC) at $3^\circ$ and $30^\circ$, computed from pairwise rotation and translation-direction errors~\cite{vggt,omega}.
Absolute trajectory error (ATE) is the root mean square error (RMSE) between predicted and GT camera centers after 3D similarity alignment ($\mathrm{Sim}(3)$).
For depth, we fit one shared scale factor per group using valid GT depth and report absolute relative error (AbsRel) and threshold accuracy $\delta_{1.25}$.
For 3D surfaces, we report bidirectional Chamfer distance (CD), normalized by the visible GT bounding-box diagonal $L$ and scaled $\times100$, and F-score ($\mathrm{F@2\%}$) at $0.02L$.
For geometric inertia, we report trace-normalized tensor error $\|\Delta\hat I\|_F$, eigenvalue error $\|\Delta\boldsymbol\lambda\|_2$, and principal-axis angular error $\theta_1$.

\noindent\textbf{Baselines.}
We compare against five zero-shot 3D foundation models: VGGT~\cite{vggt}, $\pi^3$-X~\cite{pi3}, DA3~\cite{da3}, MapAnything~\cite{mapanything}, and \vomega{}~\cite{omega}.
We also evaluate a correspondence pipeline combining SuperPoint~\cite{superpoint}, LightGlue~\cite{lightglue}, and MAGSAC++~\cite{magsac} with calibrated intrinsics $K^*$.
Additionally, SPNv2~\cite{park2024robust}, Spacecraft-UDA~\cite{perez2023spacecraft}, and FastPose-ViT~\cite{fastpose_vit} are evaluated on Tango images from SPEED+ and SHIRT.
The single-view shape estimator SAT-SQ~\cite{spe3r} is evaluated on SPE3R test targets.

\begin{figure*}[tp]
\centering
\includegraphics[width=0.93\textwidth]{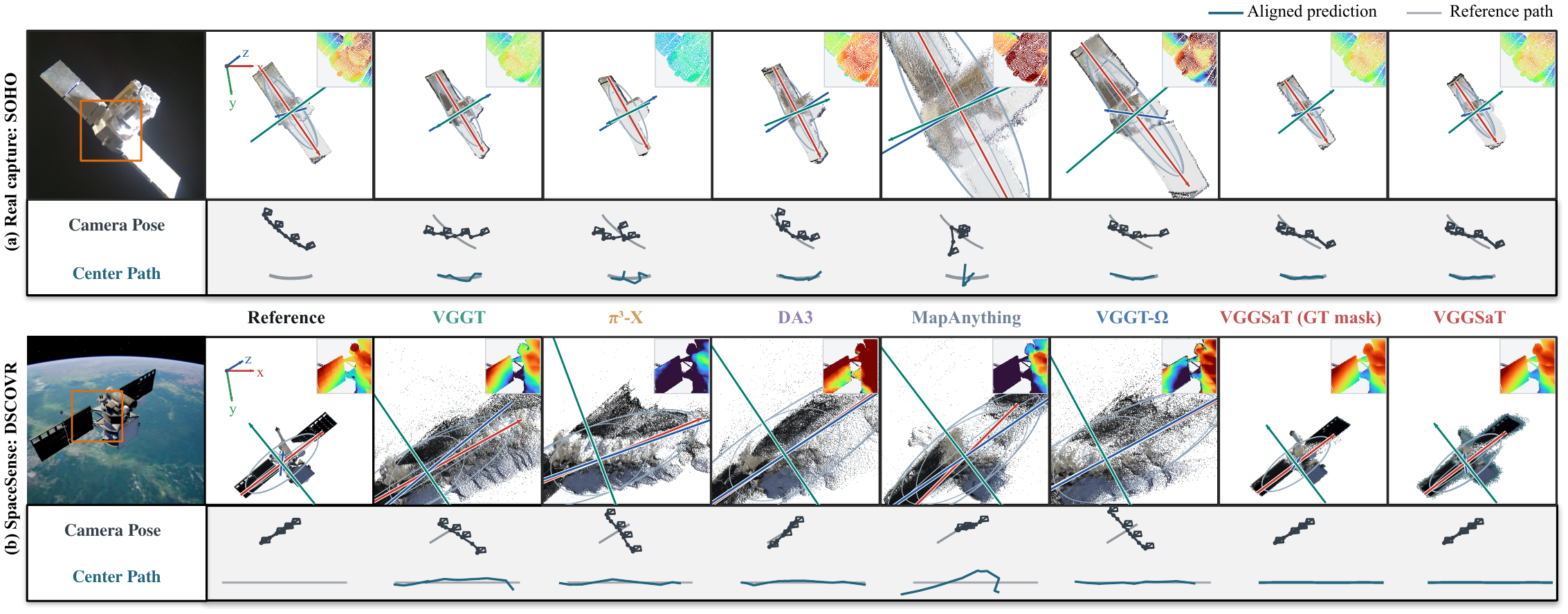}
\caption{\textbf{3D reconstruction of non-cooperative targets.}
We compare reconstructed 3D surfaces and aligned camera poses against five 3D foundation models. The FRESH input is enlarged for display. Insets show depth in the regions marked by orange boxes. The last column uses \sat{}'s predicted foreground mask for point selection, while the other columns use valid GT depth.}
\label{fig:geometry_main}
\end{figure*}

\begin{figure*}[t]
\centering
\includegraphics[width=0.88\textwidth]{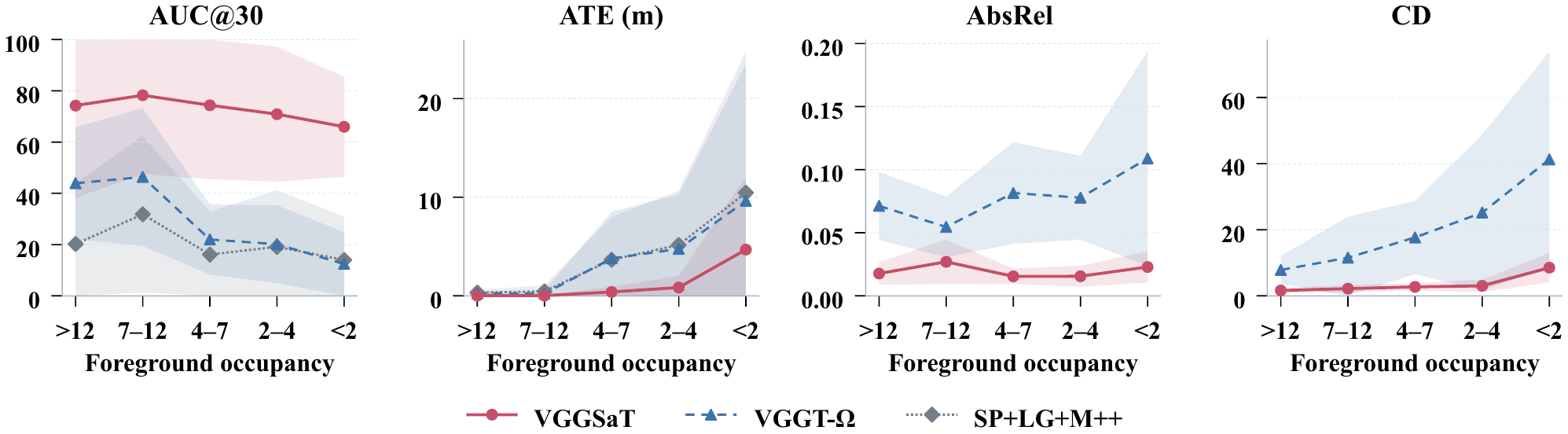}
\caption{\textbf{Performance across foreground occupancy.}
We compare \sat{} with \vomega{} and SP+LG+M++. Curves show means across datasets, with shaded regions indicating one standard deviation. \sat{} maintains higher pose accuracy than both baselines and lower depth and reconstruction errors than \vomega{} across all occupancy ranges.}
\label{fig:pose_assessment}
\end{figure*}

\subsection{Pose Estimation}
\label{sec:pose}
\Cref{tab:pose} shows that \sat{} achieves the highest pose AUC at both thresholds on synthetic and real images.
It achieves $89.48\%$ $\mathrm{AUC@30}$ on synthetic images and $45.56\%$ on real captures.
Compared with \vomega{}, \sat{} improves $\mathrm{AUC@30}$ by $153.4\%$ and $101.4\%$, respectively.
At the stricter $3^\circ$ threshold, \sat{} also outperforms all compared methods, including the calibrated SP+LG+M++ correspondence pipeline.
\GeometryDepthResultsTable

The improvement also extends to spacecraft excluded from training, with $93.24\%$ synthetic and $62.97\%$ real $\mathrm{AUC@30}$ on unseen targets.
\Cref{tab:supported_targets}a compares \sat{} with spacecraft-specific pose estimators on Tango.
We do so because these methods are trained specifically for this target, allowing a fair comparison.
Although \sat{} has not seen Tango during training, it achieves $79.46\%$ and $82.81\%$ $\mathrm{AUC@30}$ on SPEED+ and SHIRT, respectively.
In contrast, SPNv2, the strongest Tango-specific model, achieves only $60.50\%$ and $47.33\%$ on the same groups.
The qualitative results in \cref{fig:geometry_main} also show that \sat{} produces more accurate camera poses and camera trajectories that align more closely with the reference.
\SupportedTargetResultsTable

\subsection{Depth and 3D Reconstruction}
\label{sec:depth_pc}
\label{sec:inertia}
We evaluate depth on valid GT pixels and point clouds against visible GT surfaces.
\sat{} selects points using predicted foreground masks; \sat{} (GT mask) and all baselines use masks derived from valid GT depth for a matched geometry comparison.
The two \sat{} variants differ only in point selection, sharing depth and camera predictions.

\Cref{tab:pointcloud} shows that \sat{} achieves the lowest depth $\mathrm{AbsRel}$ on both synthetic and real images.
Using its own predicted masks for point selection, \sat{} achieves surface $\mathrm{CD}$ of $5.91$ on synthetic images and $3.76$ on real images, outperforming all GT-mask baselines in the table.
Using GT masks further reduces its $\mathrm{CD}$ to $4.76$ and $3.57$, respectively.
\sat{} also outperforms the spacecraft-specific SAT-SQ in depth and pose estimation (\cref{tab:supported_targets}b).

The qualitative comparisons in \cref{fig:geometry_main} show differences in both depth maps and fused 3D surfaces.
On the FRESH SOHO sequence, \sat{} recovers the body and solar panels with a camera path close to the reference.
Its depth inset also follows the reference surface variation.
On DSCOVR, \sat{} reconstructs a compact body and distinct solar panels, with less point dispersion around their edges.

We further use the reconstructed surfaces to estimate geometric inertia and principal axes.
After centering each point cloud, we compute its geometric inertia tensor with equal point weights and normalize the tensor by its trace.
GT inertia and axes use the visible GT surface.
The axis error $\theta_1$ is the smaller angle between the predicted and GT minimum-inertia axes.
In \cref{tab:inertia}, \sat{} (GT mask) achieves the lowest tensor, eigenvalue, and principal-axis errors on unseen targets, reducing the principal-axis error by $73.9\%$ relative to MapAnything.
With predicted foreground masks, \sat{} also improves 3D reconstruction in \cref{tab:pointcloud} and geometric inertia estimation on unseen targets in \cref{tab:inertia}, compared with baselines evaluated with GT masks.
The recovered axes provide directional cues for defining a target-centered geometric frame from the visible surface.
\InertiaResultsTable

\subsection{Robustness to Foreground Occupancy}
\label{sec:target_size}
When a spacecraft occupies only a small part of the image, fewer target pixels are available for cross-view matching and surface reconstruction.
We define foreground occupancy as the foreground pixel fraction averaged over ten views and divide the 964 depth-annotated test groups into five ranges: below $2\%$, $2\%$ to $4\%$, $4\%$ to $7\%$, $7\%$ to $12\%$, and above $12\%$.
Across all ranges in \cref{fig:pose_assessment}, \sat{} achieves higher $\mathrm{AUC@30}$ and lower $\mathrm{ATE}$ than both baselines, together with lower depth $\mathrm{AbsRel}$ and surface $\mathrm{CD}$ than \vomega{}.
Although \sat{} also degrades as foreground occupancy decreases, the decline in pose accuracy and reconstruction quality is less severe than for \vomega{}.
These results demonstrate \sat{}'s robustness to varying foreground occupancy in both spacecraft pose estimation and 3D reconstruction.
Full results for all compared methods and metrics are provided in the supplement.

\subsection{Spaceflight Applications}
\label{sec:real_spaceflight}
\RealSpaceflightResultsTable
\AblationResultsTable
Non-cooperative targets extend beyond satellites to asteroids, comet nuclei, and asteroid moons.
During approach, relative motion estimates support navigation, while surface geometry helps select observation viewpoints and inspect the target's shape.
Joint estimation relates these viewpoints to the visible surface in a common 3D frame.
We test zero-shot transfer using NASA PDS and ESA PSA images of targets absent from CrossSatellite training~\cite{barnouin2021hayabusa,sugita2022hayabusa2,esa2018rosetta,ernst2023draco}.
These natural bodies test whether the learned geometry generalizes beyond spacecraft shapes and appearances under real mission conditions.
\Cref{tab:real_spaceflight} shows improved pose and surface reconstruction without a target CAD model at inference; reconstructions from NASA imagery~\cite{nasaImageLibrary} appear in the supplement.

\subsection{Ablation Study}
\label{sec:fg_evidence}
\Cref{tab:ablation_structure} evaluates architectural components and losses under the same training setup.
Compared with direct \vomega{} finetuning with the original geometric objectives, the full model improves pose estimation and surface reconstruction.
Removing asymmetric foreground conditioning weakens reconstruction, highlighting the value of target information for aggregation and camera prediction.
The alternatives in \cref{fig:mechanism_vis} favor mean pooling before aggregation and foreground weighting afterward, with the final update applied to the camera token.
The mask head supports foreground boundary learning and improves the geometry features shared with depth prediction.
Finally, the depth relief and relative translation objectives complement the original losses by preserving local surface detail and improving consistency between camera viewpoints.

%% file: tables/supported_target_results.tex
\newcommand{\SupportedTargetResultsTable}{%
\begin{table}[t]
\caption{\textbf{Comparison with spacecraft-specific methods.} (a) Pose estimation on Tango using 64 SPEED+ and 64 SHIRT test groups. (b) Pose and depth comparison with SAT-SQ on SPE3R test targets.}
\label{tab:supported_targets}
\centering\footnotesize\setlength{\tabcolsep}{2pt}\renewcommand{\arraystretch}{1.04}
\begin{tabularx}{\columnwidth}{>{\raggedright\arraybackslash}Xrrrr}
\toprule
\textbf{(a) Tango} & \multicolumn{2}{c}{SPEED+} & \multicolumn{2}{c}{SHIRT} \\
\cmidrule(lr){2-3}\cmidrule(l){4-5}
Method & AUC@3 & AUC@30 & AUC@3 & AUC@30 \\
\midrule
FastPose-ViT~\cite{fastpose_vit} & 0.02 & 3.94 & 0.03 & 3.98 \\
SPNv2~\cite{park2024robust} ($K^*$) & \underline{9.29} & \underline{60.50} & \underline{4.31} & \underline{47.33} \\
Spacecraft-UDA~\cite{perez2023spacecraft} ($K^*$) & 0.98 & 13.41 & 0.23 & 5.36 \\
\vomega{}~\cite{omega} & 0.39 & 16.98 & 3.78 & 47.25 \\
\midrule
\rowcolor{satnavy!8}
\sat{} & \textbf{14.42} & \textbf{79.46} & \textbf{25.10} & \textbf{82.81} \\
\midrule
\textbf{(b) SPE3R} & AUC@3 & AUC@30 & AbsRel & $\delta_{1.25}$ \\
\midrule
SAT-SQ~\cite{spe3r} & 0.00 & 0.91 & 5.2007 & 69.75 \\
\vomega{}~\cite{omega} & \underline{2.65} & \underline{39.93} & \underline{0.0530} & \underline{99.09} \\
\midrule
\rowcolor{satnavy!8}
\sat{} & \textbf{30.90} & \textbf{86.98} & \textbf{0.0092} & \textbf{100.00} \\
\bottomrule
\end{tabularx}
\end{table}
}

%% file: sec/6_conclusion.tex
\section{Conclusion}
\label{sec:conclusion}
We introduced \sat{}, a feed-forward model for joint spacecraft pose estimation and 3D reconstruction from RGB images.
Asymmetric foreground conditioning and dense mask prediction, together with depth relief and relative translation supervision, adapt a large-scale 3D foundation model to orbital scenes.
CrossSatellite unifies diverse datasets and additional renderings under a common protocol to support training and evaluation at scale.
Experiments show substantial improvements over pretrained baselines, with strong generalization to unseen targets and real imagery.
Geometric inertia and principal-axis estimates from CrossSatellite reconstructions summarize the target's visible shape.
The model also recovers pose and geometry for unfamiliar objects directly from real spaceflight imagery.
Together, these results open new opportunities for visual navigation, target inspection, and geometric characterization of non-cooperative space objects.